\PassOptionsToPackage{table}{xcolor}
\documentclass[letterpaper]{article} 
\usepackage{aaai2027}  
\usepackage[hyphens]{url}  
\usepackage{graphicx} 
\usepackage{natbib}  
\usepackage{caption} 
\usepackage{microtype}
\usepackage{graphicx}
\usepackage{subcaption}
\usepackage[table]{xcolor}
\usepackage{booktabs}
\usepackage{multirow}
\usepackage{tabularx}
\usepackage{adjustbox}
\usepackage{makecell}
\usepackage{array}

\usepackage{amsmath}
\usepackage{amssymb}

\usepackage{comment}

\usepackage{mathtools}
\usepackage{amsthm}
\usepackage[textsize=tiny]{todonotes}
\usepackage{algorithm}
\usepackage[ruled,vlined,linesnumbered,algo2e]{algorithm2e}
\usepackage{tcolorbox}
\usepackage{marvosym}
\usepackage{pifont}
\usepackage{tikz}
\usetikzlibrary{calc}
\usepackage{xurl}
\usepackage[capitalize,noabbrev]{cleveref}
\usepackage{algorithm}
\usepackage{algorithmic}
\definecolor{LightRed}{RGB}{255,230,230}
\definecolor{LightBlue}{RGB}{225,240,255}
\theoremstyle{plain}

\theoremstyle{definition}

\theoremstyle{remark}

\definecolor{step1bg}{HTML}{FFF8DC}
\definecolor{step2bg}{HTML}{D4EAE0}
\definecolor{step3bg}{HTML}{D9ECFC}
\usetikzlibrary{calc}

\newtcolorbox{graybox}[1][]{
	colback=gray!2,
	colframe=gray!70,
	boxrule=0.7pt,
	arc=2mm,
	left=0mm, right=0mm, top=0mm, bottom=0mm,
	halign=center,  
	#1
}

\usepackage{newfloat}
\usepackage{listings}
\DeclareCaptionStyle{ruled}{labelfont=normalfont,labelsep=colon,strut=off} 
\floatstyle{ruled}
\newfloat{listing}{tb}{lst}{}
\floatname{listing}{Listing}

\usepackage{booktabs}

\title{SP-LoRA: Functional Subspace Decomposition for Stable-Plastic LoRA-based Continual Learning}

\author{
    Junkang Liu\textsuperscript{\rm 1},
    Fanhua Shang\textsuperscript{\rm 1}\corresponding,
    Jin Liu\textsuperscript{\rm 2}\corresponding,
    Hongying Liu\textsuperscript{\rm 3}
}
\affiliations{
    \textsuperscript{\rm 1}College of Intelligence and Computing, Tianjin University, Tianjin, China\\
    \textsuperscript{\rm 2}School of Cyber Engineering, Xidian University, China\\
    \textsuperscript{\rm 3}Medical College, Tianjin University, Tianjin, China\\
    fhshang@tju.edu.cn, jinliu9787@gmail.com
}

\begin{document}

\maketitle

\begin{abstract}	
Continual learning (CL) aims to adapt models to evolving tasks while
preserving previously acquired knowledge. 
With the emergence of parameter-efficient fine-tuning (PEFT),
Low-Rank Adaptation (LoRA) has become a promising approach for
continual adaptation of large pretrained models. 
However, existing LoRA-based CL methods predominantly follow an
isolation paradigm, where task updates are separated to reduce
interference. 
In this work, we show that such an isolation strategy overlooks the
functional roles of LoRA update directions: shared subspaces can
encode transferable knowledge beneficial for future tasks, while
isolated directions may provide insufficient adaptation capacity.
Therefore, the stability--plasticity dilemma in LoRA-based CL is
not merely an optimization issue, but fundamentally a subspace
allocation problem.
Motivated by this observation, we revisit LoRA from the perspective
of feature-subspace projection and propose Stable-Plastic LoRA
(\texttt{SP-LoRA}), a principled subspace decomposition framework
that separates LoRA adaptation into two complementary components:
a stable subspace for accumulating transferable knowledge and a
residual plastic subspace for discovering task-specific variations.
By explicitly controlling the functional roles of LoRA projection
spaces and optimizing their corresponding updates through
subspace-aware gradient learning, \texttt{SP-LoRA} achieves
simultaneous knowledge preservation and efficient adaptation.
Furthermore, we introduce a feature-aware merging strategy that
consolidates learned updates while mitigating representation drift.
Extensive experiments on diverse continual learning benchmarks
demonstrate that \texttt{SP-LoRA} outperforms existing
PEFT-based CL approaches, validating the effectiveness of functional
subspace decomposition for balancing stability and plasticity.
\end{abstract}

\begin{links}
    \link{Code}{https://github.com/junkangLiu0/SP-LoRA}
\end{links}

\section{Introduction}

\begin{figure}[t]
	\centering
	\captionsetup[subfigure]{font=small,labelfont=bf}
	\begin{subfigure}[t]{0.49\linewidth}
		\centering
		\includegraphics[width=\linewidth]{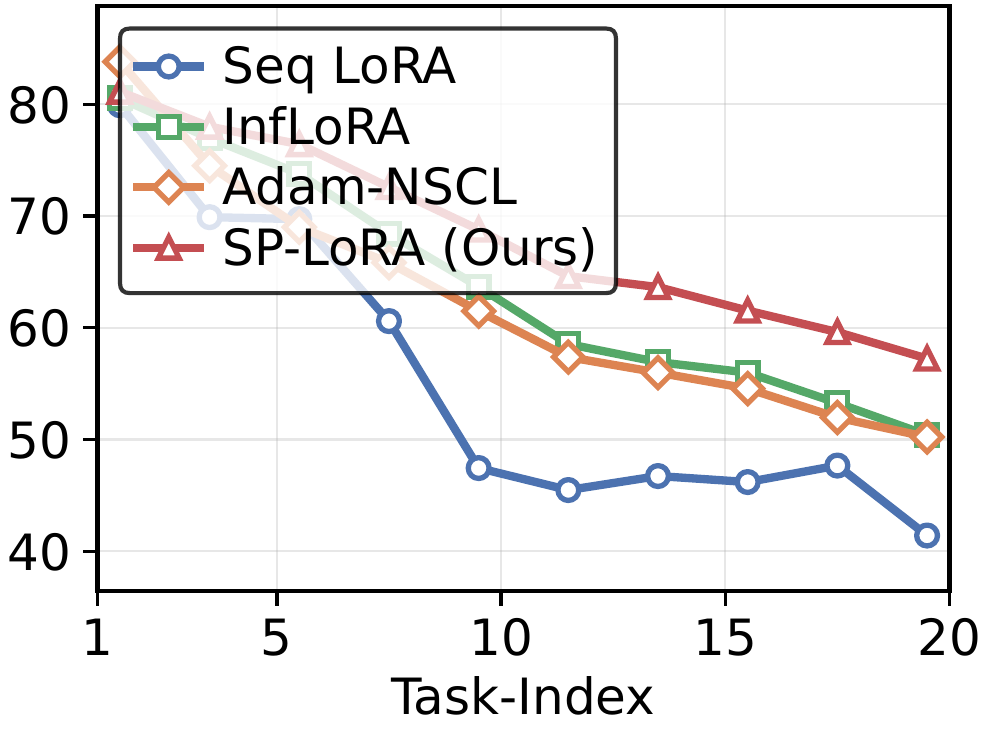}
		\caption{Old-task accuracy}
		\label{fig:sp_old}
	\end{subfigure}
	\hfill
	\begin{subfigure}[t]{0.49\linewidth}
		\centering
		\includegraphics[width=\linewidth]{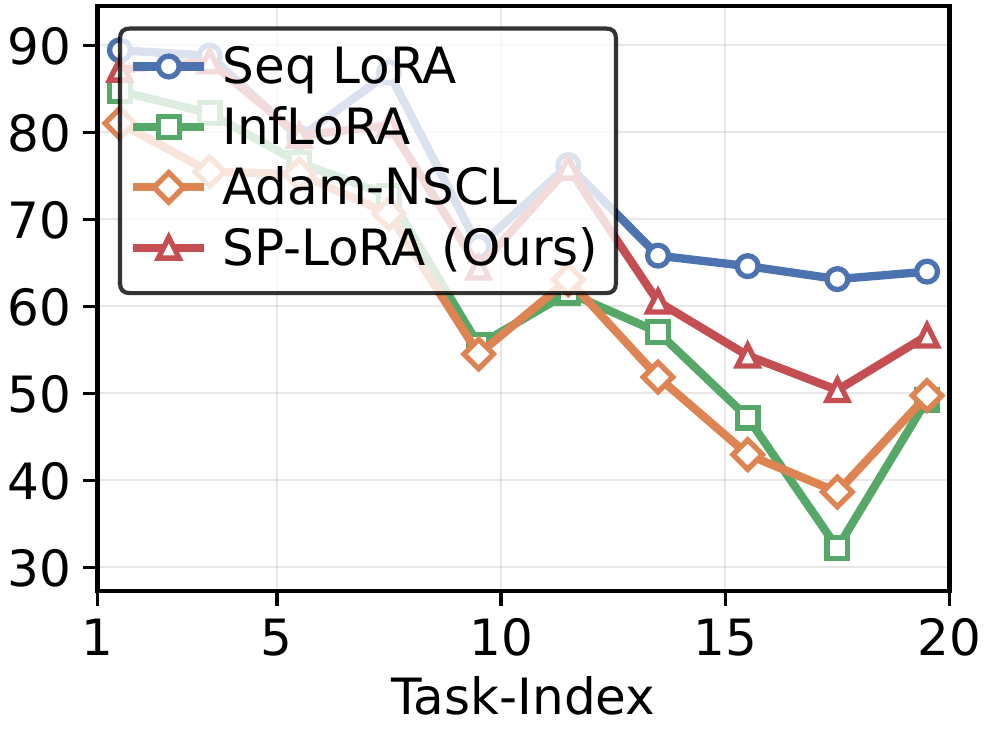}
		\caption{New-task accuracy}
		\label{fig:sp_new}
	\end{subfigure}
	\begin{subfigure}[t]{1\linewidth}
		\centering
		\includegraphics[width=\linewidth]{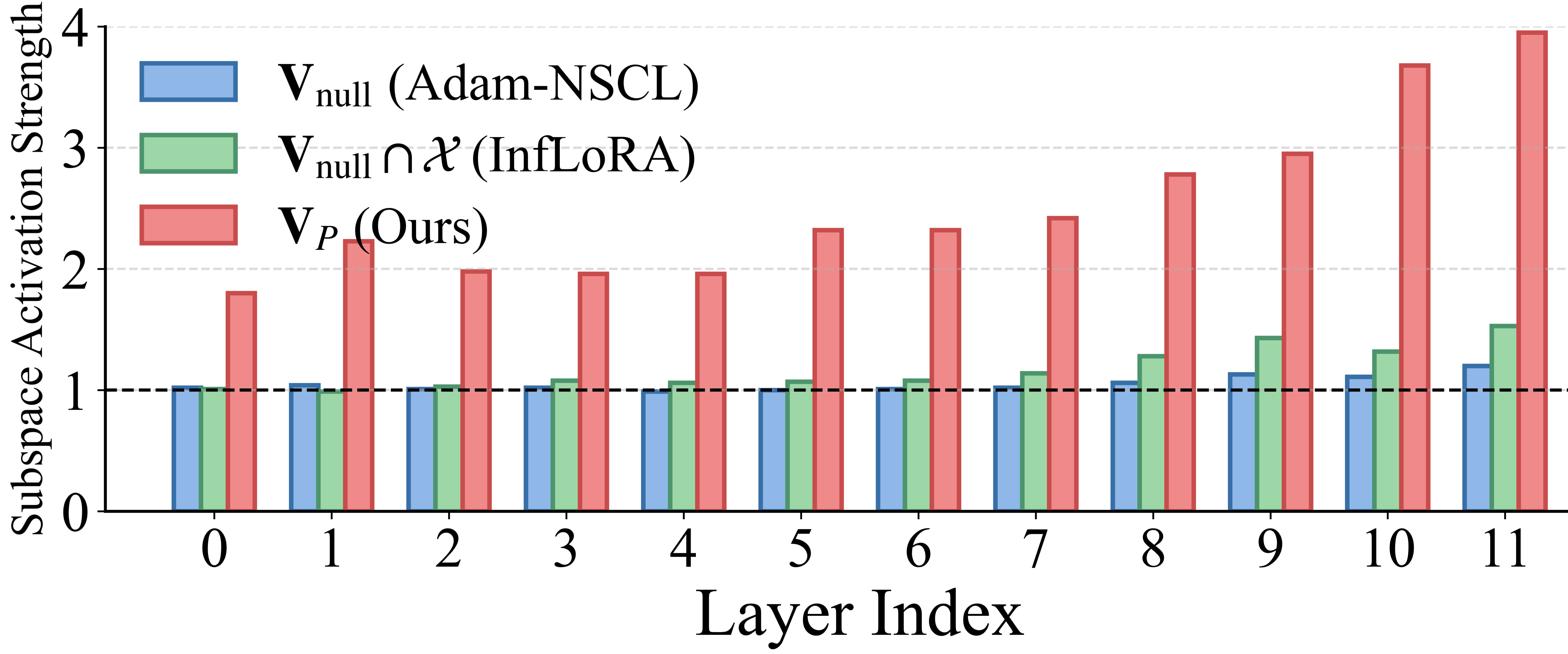}
		\caption{Subspace activation strength}
		\label{fig:sp_new}
	\end{subfigure}
	\caption{
		(a,b) Accuracy curves (Acc vs. task index) of old and new tasks during CL on 
		20S-ImageNetA. Existing methods face a stability--plasticity dilemma: InfLoRA preserves old knowledge but limits plasticity, whereas Seq-LoRA improves adaptation but suffers from forgetting. \texttt{SP-LoRA} achieves a superior stability--plasticity balance. (c) Subspace activation strength ($\left\|\boldsymbol  {X}^{t}\boldsymbol{V}_{\text{null}}\right\|_{F}^{2}$) on null space $\boldsymbol{V}_{\text{null}}$ in different layers. Existing null-space-based methods (e.g., InfLoRA) rely on null spaces to prevent forgetting, but these spaces have weak activation for new-task features, limiting plasticity.
	}
	\label{fig:sp_curve}
\end{figure}

Continual learning (CL) aims to continuously adapt models to evolving tasks without sacrificing previously acquired knowledge~\cite{EwC, lorapmNIPS25,2021nullspace}.
With the rapid development of foundation models, the objective of CL has shifted from learning representations from scratch to efficiently adapting pretrained representations under limited computation and memory constraints~\cite{2021clip, cheng2024disentangled,liu2024fedbcgd,liu2025fedmoswa}.
Unlike conventional fine-tuning, Low-Rank Adaptation (LoRA)~\cite{lora} performs adaptation within a low-dimensional update subspace rather than the full parameter space.
Therefore, the design of LoRA update subspaces becomes a fundamental factor that determines whether knowledge can be effectively preserved and acquired in CL~\cite{ infloraCVPR24,liu2025fednsam,liu2026fedadamw,liu2025fedmuon,liu2025dpfedpgn,liu2026fedpac,qian2025reasoning}.

\begin{figure*}[bt]
	\centering
	\includegraphics[width=0.98\textwidth]{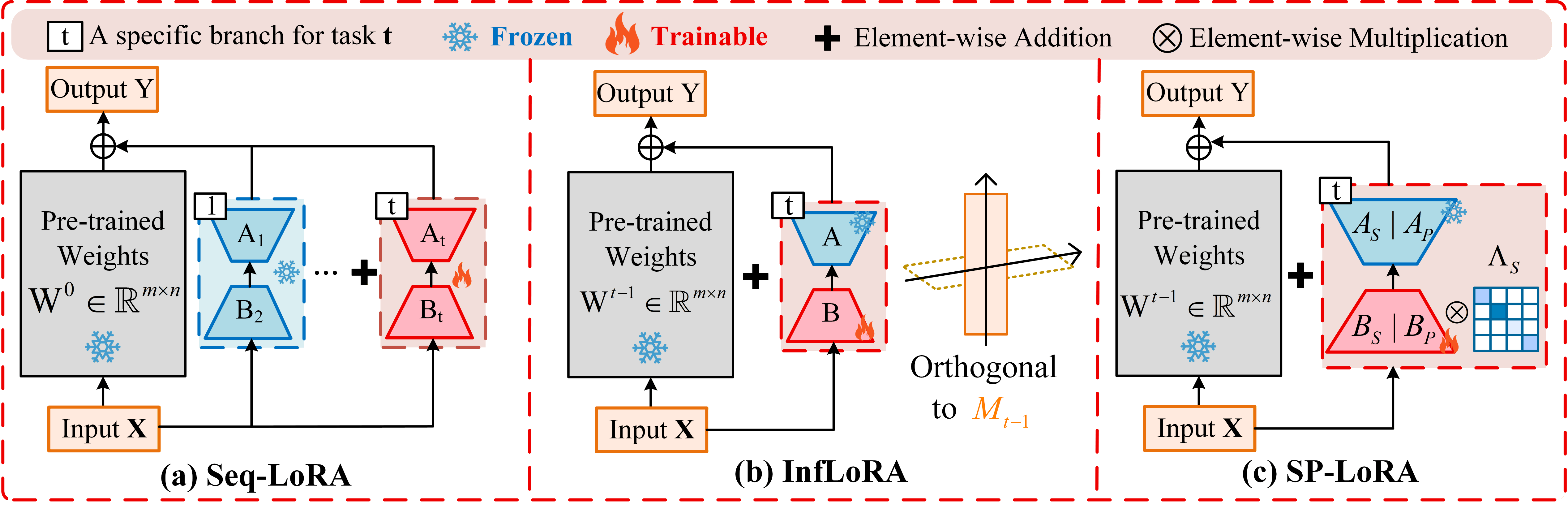}
	\caption{Comparison of different LoRA-based CL paradigms.
		(a) Seq-LoRA employs independent adapters, 
		(b) InfLoRA preserve previous knowledge by restricting updates to isolated directions, 
		(c) \texttt{SP-LoRA}  adaptively decomposes LoRA into stable and residual plastic subspaces  to jointly achieve knowledge sharing and task specialization. 
	}\label{fig:intro}
\end{figure*}

\begin{figure}[t]
	\centering
	\captionsetup[subfigure]{font=small,labelfont=bf}
	\begin{subfigure}[t]{0.48\linewidth}
		\centering
		\includegraphics[width=\linewidth]{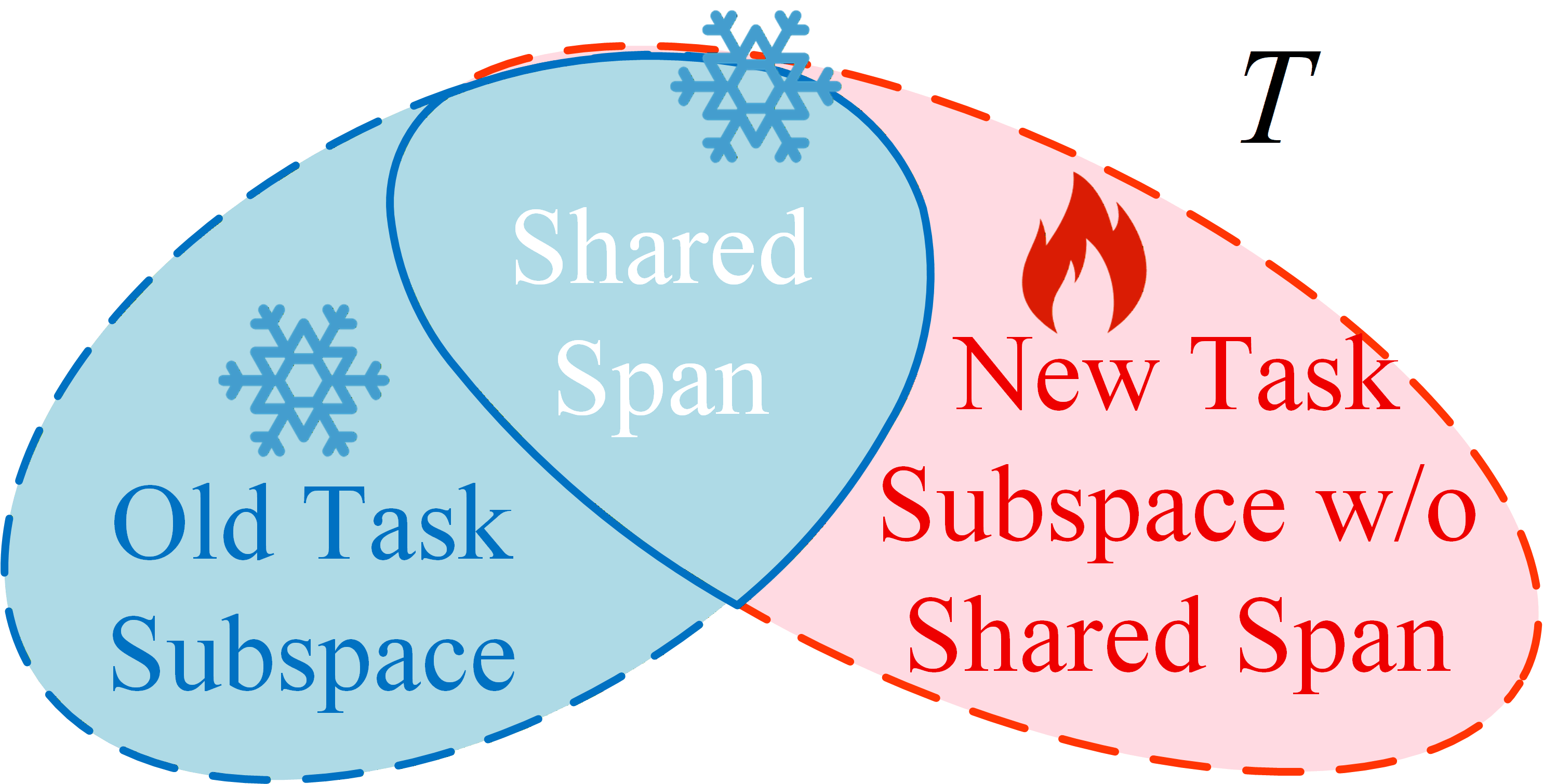}
		\caption{Null-space Assumption}
		\label{fig:sp_old}
	\end{subfigure}
	\hfill
	\begin{subfigure}[t]{0.48\linewidth}
		\centering
		\includegraphics[width=\linewidth]{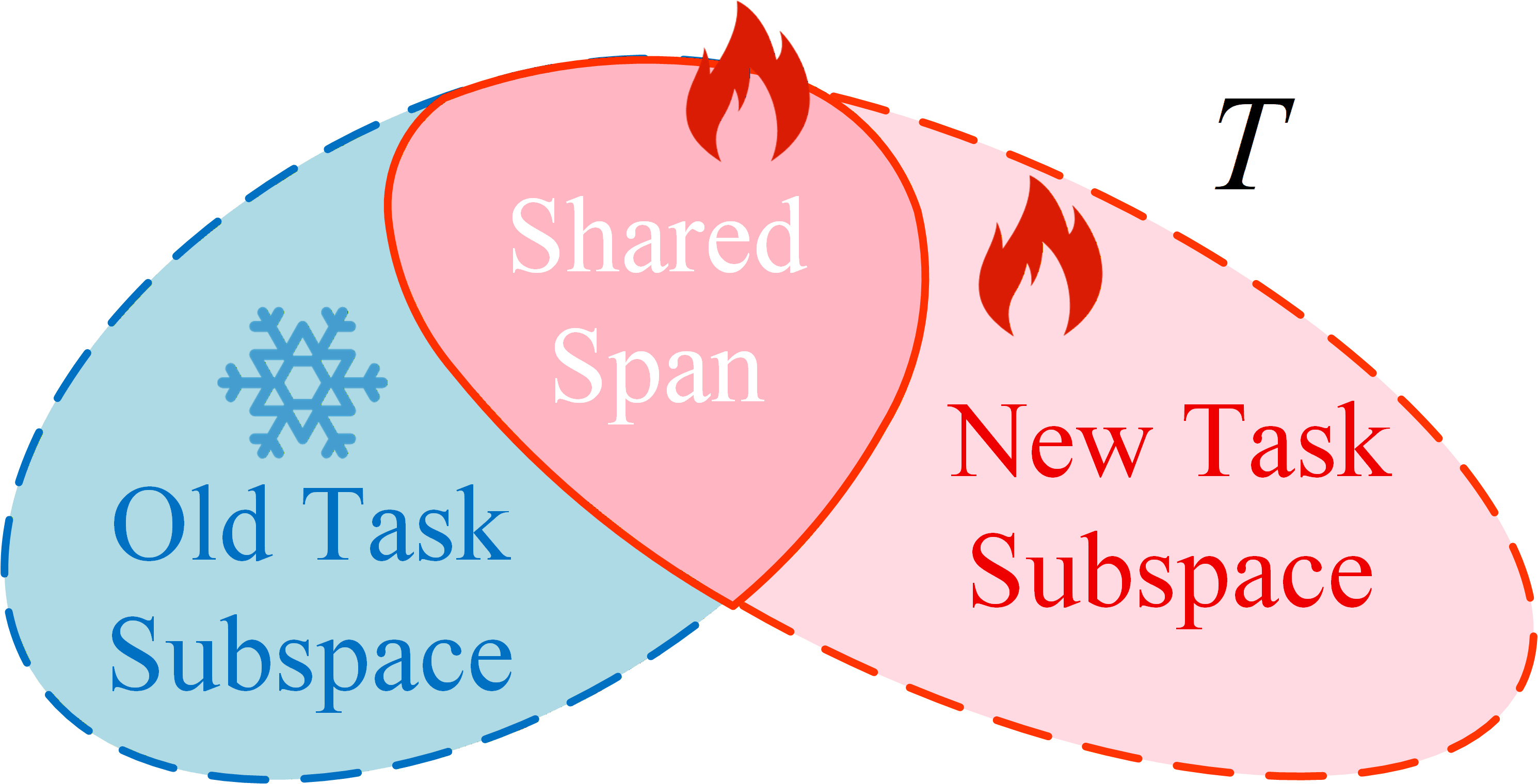}
		\caption{Our Framework}
		\label{fig:sp_new}
	\end{subfigure}
	\caption{
		(a) Null-space methods avoid shared spans to reduce forgetting but hinder knowledge transfer. (b) Our framework exploits shared knowledge while learning task-specific directions for better stability–plasticity balance. 
	}
	\label{fig:assump}
\end{figure}

Recent LoRA-based CL methods mainly address forgetting from the perspective of null-space, which preserve old knowledge by restricting updates to directions insensitive to previous tasks. 
As illustrated in Figure~\ref{fig:intro}, null-space-based approaches such as InfLoRA~\cite{infloraCVPR24} construct task-specific subspaces by restricting new updates into directions orthogonal to previous tasks.
Although these strategies effectively reduce interference, they rely on an implicit assumption:
\textit{directions shared by different tasks are harmful because they may cause interference and should be avoided.}

However, we argue that this isolation-based assumption overlooks the functional roles of different adaptation directions in Figure \ref{fig:assump}.
In LoRA, a shared direction is not necessarily an interfering direction; instead, many shared directions encode transferable knowledge that benefits future tasks.
Consequently, aggressively separating tasks may improve stability but inevitably suppress knowledge transfer and reduce plasticity.
This phenomenon is illustrated in Figure~\ref{fig:sp_curve}(a,b):
InfLoRA achieves better old-task retention but suffers from limited new-task adaptation, whereas Seq-LoRA provides stronger plasticity at the cost of severe forgetting.

Moreover, existing null-space-based approaches~\cite{infloraCVPR24,olora-acl2023} make another implicit assumption:
\textit{directions that are inactive for previous tasks are naturally suitable for learning future tasks.}
However, inactivity does not imply usefulness.
A direction can be irrelevant to previous tasks while still being ineffective for the current task.
Especially when task distributions are correlated, estimated null spaces may contain directions with weak activation for new-task features, resulting in conservative but suboptimal adaptation spaces.
We empirically observe in Figure~\ref{fig:sp_curve}(c) that null-space-based methods rely on regions that exhibit limited activation for new tasks, thereby restricting plasticity.

These observations reveal a deeper limitation of existing LoRA-based CL:
the stability--plasticity dilemma is not merely an optimization issue, but fundamentally a subspace design problem.
The key challenge is therefore not simply avoiding interference, but discovering update subspaces with different functional roles:
one for accumulating transferable knowledge and another for acquiring task-specific knowledge.

\begin{graybox}
	\textit{
		How can we design LoRA update subspaces that preserve transferable knowledge while enabling effective task-specific adaptation?
	}
\end{graybox}

Motivated by this insight, we propose \underline{S}table-\underline{P}lastic \underline{Lo}w-\underline{R}ank \underline{A}daptation (\texttt{SP-LoRA}), which revisits LoRA from a subspace functional decomposition perspective.
Instead of isolating task updates, \texttt{SP-LoRA} decomposes LoRA adaptation into two complementary subspaces:
(i) a \textit{\textbf{stable subspace}} that captures transferable directions shared across tasks;
(ii) a \textit{\textbf{residual plastic subspace}} that discovers task-specific directions with minimal interference to historical knowledge.

\textbf{Our main contributions} can be summarized as follows:\\
\textbf{$\bullet$} 
We uncover a limitation of existing LoRA-based CL methods:
they treat update isolation as a general solution to forgetting,
while overlooking that different update directions serve distinct
functional roles in knowledge preservation and transfer.
Through a functional subspace perspective, we reveal that effective
continual adaptation requires decomposing update directions into
transferable and task-specific components rather than simply
separating task updates.\\
\textbf{$\bullet$} 
We propose \texttt{SP-LoRA}, a functional subspace decomposition framework for LoRA-based CL.
Instead of  strict task isolation, \texttt{SP-LoRA} decomposes LoRA into a stable subspace for accumulating transferable knowledge and a residual plastic subspace for discovering task-specific knowledge.
Based on this decomposition, \texttt{SP-LoRA} introduces a  feature-aware merging strategy according to their functional roles, achieving a better stability--plasticity balance.\\
\textbf{$\bullet$} 
Extensive experiments on diverse continual learning benchmarks demonstrate that \texttt{SP-LoRA} consistently achieves sota performance among PEFT CL, validating the effectiveness of functional subspace decomposition for continual adaptation.

\begin{figure*}[!t]
	\centering
	\includegraphics[width=1.00\textwidth]{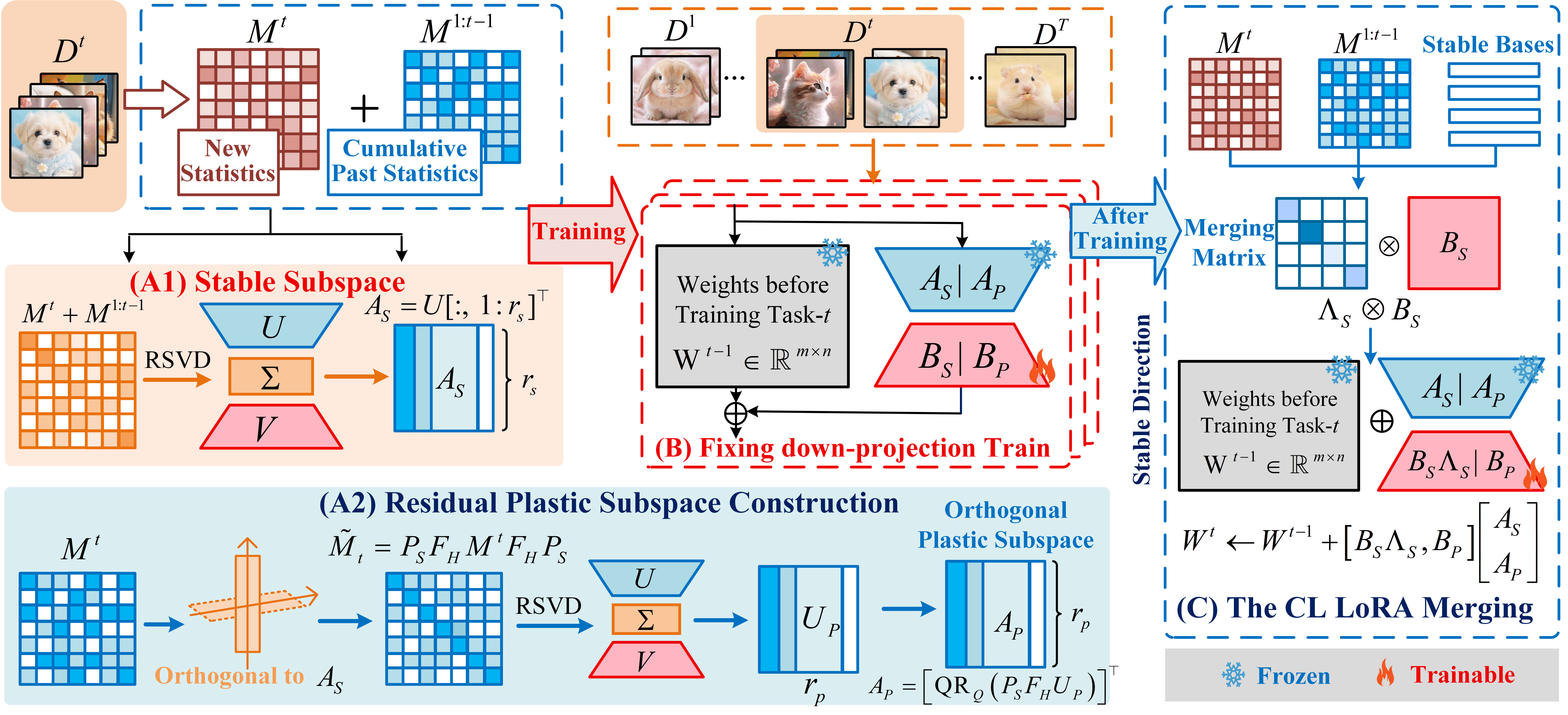}
	\caption{  Overall framework. At Task-$t$, we freeze backbone weight $\boldsymbol W^{t-1}$ and insert a   LoRA module. (A1,A2) We decompose the update space into stable \& residual plastic subspaces for LoRA down-projections. (B) Then we freeze down-projections and train up-projections on $\mathcal{D}^t$. (C) After training, the LoRA updates are integrated into backbone with a recalibration merging.}\label{fig: overall_framework}
\end{figure*}

\section{Related Work}

\textbf{PEFT-based Continual Learning.} PEFT has emerged as a dominant paradigm for continual learning, where a frozen backbone is adapted via lightweight task-specific modules. Prompt-based methods~\cite{codaCVPR23, cpromptCVPR24} maintain a prompt pool and dynamically select or update prompts for task encoding, while PGP~\cite{pgpICLR24} and VPT-NSP~\cite{vptnspNIPS-24} provide theoretical guarantees by enforcing gradient projection to mitigate forgetting.
Adapter-based methods~\cite{DIA-cvpr25, ssaitCVPR24, he2025ckaa, wang2026ekpc, liang2025lorasculpt} insert bottleneck modules into transformer layers to alleviate forgetting via capacity expansion or feature drift compensation, though they typically lack explicit modeling of task-wise representation geometry.
Recently, LoRA-based methods have gained increasing attention due to their simplicity and transferability. SD-LoRA~\cite{sdloraICLR25} decouples direction and magnitude learning, while O-LoRA~\cite{olora-acl2023} and InfLoRA~\cite{infloraCVPR24} constrain updates to the estimated null space of previous tasks to preserve prior outputs. However, such designs neglect shared subspaces and may hinder transfer.  
 BiLoRA~\cite{biloraCVPR25} and PLAN~\cite{planICCV25} further impose orthogonality constraints on LoRA projections, improving stability but relying on rigid subspace partitioning that fails to capture task geometry, leading to a suboptimal stability–plasticity trade-off. 
LoDA~\cite{he2026task} uses two separate LoRA adapters for shared
and task-specific adaptation and identifies update directions
using task-dependent projection energy.
SplitLoRA~\cite{qiu2025splitlora} separates optimization gradients
to mitigate interference.
MLoRA~\cite{liu2026mlora} selects adaptation directions by their current-to-historical feature response and orthogonalizes momentum to reduce spectral concentration.
\texttt{SP-LoRA} partitions the rank of a single adapter into
a stable component that retains transferable knowledge and a plastic
component that captures current-task residuals. It adaptively selects
the stable rank and uses projected Gram matrices to jointly
recalibrate the stable up-projection before merging.


\section{Methodology}

 \textbf{Problem Definition.}
We consider a class-incremental learning scenario consisting of $T$ tasks presented sequentially. Each task $t$ provides a training set $\mathcal{D}^{t}=\{(x_i^t,y_i^t)\}_{i=1}^{N_t}$, where $x_i^t\in\mathbb{R}^{H\times W\times C}$ and $y_i^t\in\mathcal{C}^{t}$ denote an input image and its label, respectively. The class sets are mutually disjoint, i.e., $\mathcal{C}^{t}\cap\mathcal{C}^{t'}=\emptyset$ for $t\neq t'$. After learning task $t$, the model is evaluated over $\bigcup_{i=1}^{t}\mathcal{C}^{i}$ without access to task identities during inference.


\textbf{Overall framework}. An overview of the proposed method is shown in Figure~\ref{fig: overall_framework}. Following existing PEFT-based methods~\cite{l2pCVPR22, ssaitCVPR24,NEURIPS2025_376b1b13,zhao2025attraction}, and the task-driven decomposition paradigm of LoDA ~\cite{he2026task}, we use a pre-trained Vision Transformer (ViT)~\cite{ViT} as backbone. At the $t$-th task, for each ViT layer, we freeze the backbone weights $\boldsymbol{W}^{t-1}$ and attach a  LoRA module, including a stable subspace for knowledge sharing and a residual plastic subspace to learn task-specific updates. After each task, we integrate the LoRA updates into the backbone weight. The stable branch is recalibrated by a merging matrix $\boldsymbol{\Lambda}_S$, while the plastic branch is directly merged (Figure~\ref{fig: overall_framework} (C)).


Let $W^{t-1}\in\mathbb{R}^{m\times n}$ be the weight matrix inherited from task $t-1$. LoRA parameterizes the adaptation as $\Delta W=BA$, where $A\in\mathbb{R}^{r\times n}$ and $B\in\mathbb{R}^{m\times r}$, with $r\ll\min(m,n)$. Given an input feature $X\in\mathbb{R}^{1\times n}$, the adapted layer produces:
\begin{equation}\label{eq:lora_forward}
	\boldsymbol{Y}=\boldsymbol{X}\big(\boldsymbol{W}^{t-1}+\boldsymbol{B}\boldsymbol{A}\big)^\top \in\mathbb{R}^{1\times m}.
\end{equation}

Theorem in \cite{he2026task,2021nullspace} indicates that the LoRA's learning capacity is determined by the magnitude of $\boldsymbol X$'s component in the subspace spanned by $\boldsymbol A$. This motivates controlling plasticity on new data and interference with past tasks by designing the down-projection $\boldsymbol A$ in a task-driven manner. Following this, we introduce a subspace decomposition LoRA with complementary roles ($\boldsymbol A_S,\boldsymbol A_P$) :
\begin{equation}
	\boldsymbol{Y}
	=
	\boldsymbol{X}
	\left(
	\boldsymbol{W}^{t-1}
	+
	\begin{bmatrix}
		\boldsymbol{B}_S\;  \boldsymbol{B}_P
	\end{bmatrix}
	\begin{bmatrix}
		\boldsymbol{A}_S \\
		\boldsymbol{A}_P
	\end{bmatrix}
	\right)^\top.
\end{equation}
We fix $\boldsymbol{A}_S \in \mathbb{R}^{r_s \times n}$ and
$\boldsymbol{A}_P \in \mathbb{R}^{r_p \times n}$, where $r_s + r_p = r$.
We learn $\boldsymbol{B}=[\boldsymbol{B}_S\;  \boldsymbol{B}_P] \in \mathbb{R}^{m \times r}$. We build $\boldsymbol{A}_S$ and
$\boldsymbol{A}_P$ via a low-rank decomposition of the current feature space: $\boldsymbol A_S$ spans a \textbf{\emph{stable subspace}} $\mathcal{A}_S := \mathrm{span}\{\boldsymbol{A}_S\}$ that aligns with dominant directions accumulated from all tasks to enable knowledge sharing and inter-task transfer, while $\boldsymbol A_P$ spans an \textbf{\emph{plastic subspace}} $\mathcal{A}_P:=\mathrm{span}(\boldsymbol{A}_P)$ that is strongly activated by the current task but weakly activated by past tasks, isolating task-specific update directions.

\begin{figure}[tb]
	\centering
	\includegraphics[width=0.45\textwidth]{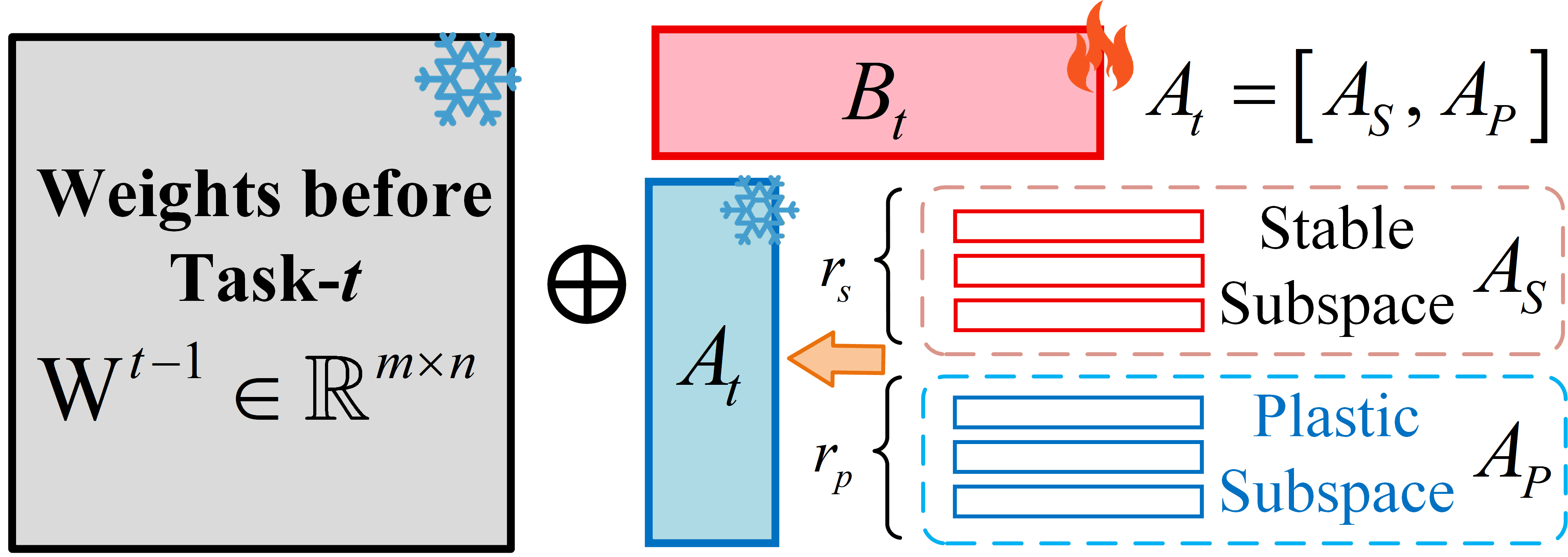}
	\caption{   LoRA Initialization via Subspace Decomposition.
	}\label{fig:sp-lora}
\end{figure}
\subsection{Stable Subspace Construction}
\textbf{Stable Subspace Bases.}
The stable component aims to preserve dominant representation
patterns accumulated across tasks, facilitating knowledge reuse.
To characterize these patterns without retaining historical
samples, we maintain layer-wise feature Gram matrices.
For task $i$, we collect input token features into
$\boldsymbol{X}^i\in\mathbb{R}^{(n_i n_b)\times n}$,
where $n_i$ and $n_b$ denote the number of samples and
patch tokens per sample, respectively.
We compute the feature statistic as
$\boldsymbol{M}^i=\boldsymbol{X}^{i\top}\boldsymbol{X}^i$
and accumulate historical statistics via
$\boldsymbol{M}^{1:t-1}=\sum_{i=1}^{t-1}\boldsymbol{M}^i$.

\begin{figure}[tb]
	\centering
	\includegraphics[width=0.45\textwidth]{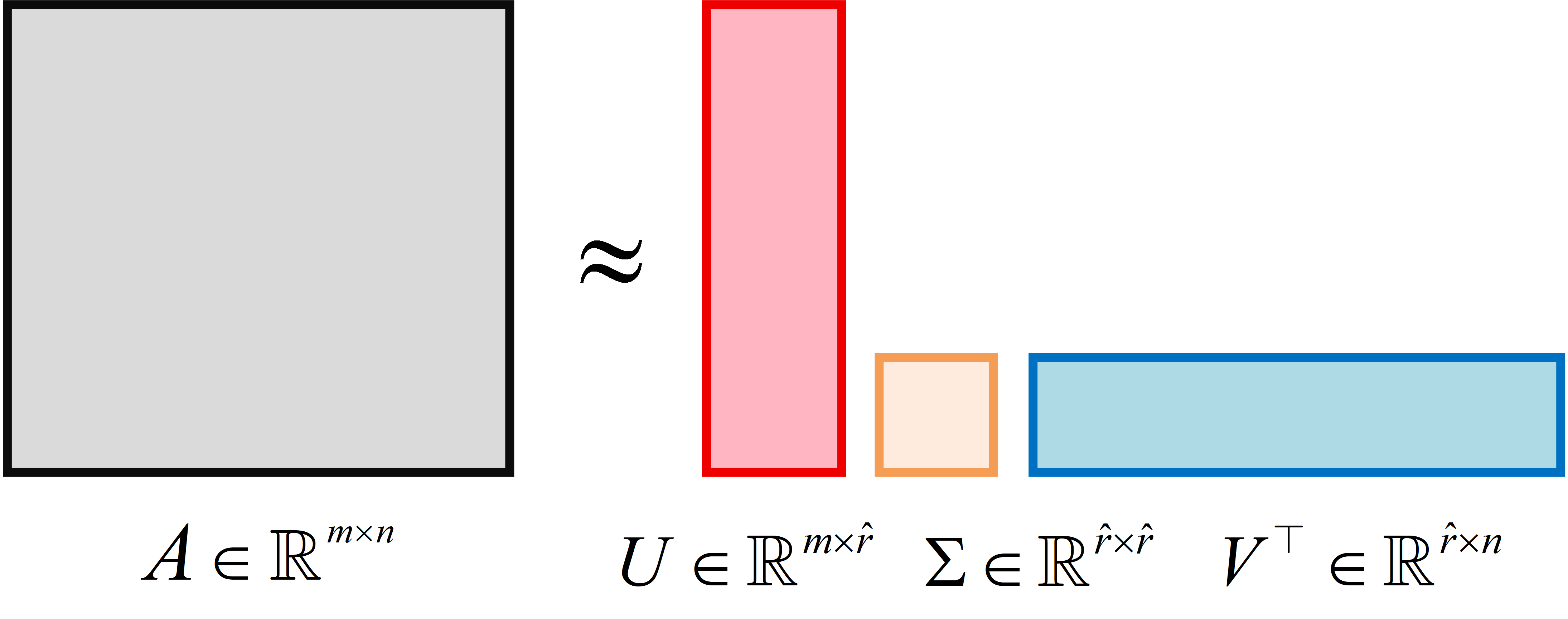}
	\caption{  Randomized Singular Value Decomposition of $\boldsymbol A$.
	}\label{fig:rsvd}
\end{figure}

Following the task-driven subspace construction of
LoDA~\cite{he2026task}, we combine historical and current-task
statistics to identify dominant representation directions.
Instead of full spectral decomposition, we employ randomized
singular value decomposition (RSVD)~\cite{halko2011finding}
to approximate the dominant subspace under the allocated
stable rank $r_s$:
$
[\boldsymbol{U}_M,\boldsymbol{\Sigma}_M,\boldsymbol{V}_M]
=
\texttt{RSVD}
(\boldsymbol{M}^{1:t-1}+\boldsymbol{M}^{t},r_s,s).
$
As illustrated in Algorithm~\ref{alg:rsvd} and
Figure~\ref{fig:rsvd}, RSVD reduces the computational overhead
by restricting spectral approximation to a low-dimensional subspace.
Finally, we initialize the stable bases as
$\boldsymbol{U}_S=\boldsymbol{U}_M$ and set
$\boldsymbol{A}_S=\boldsymbol{U}_S^\top$.

\begin{algorithm}[tb]
	\caption{\texttt{RSVD}$(A,\hat{r},s)$}
	\label{alg:rsvd}
	
	\begin{algorithmic}[1]		
		\STATE \textbf{Input:} Matrix 
		$A\in\mathbb{R}^{m\times n}$, target rank 
		$\hat r>0$, oversampling parameter $s>0$.		
		\STATE \textbf{Output:} $U,\Sigma,V$.		
		\STATE $l=\hat r+s$, and generate a random Gaussian matrix
		$\Omega\in\mathbb{R}^{n\times l}$.		
		\STATE $Y=A\Omega\in\mathbb{R}^{m\times l}$, and compute the QR decomposition
		$Y=QR$.	
		\STATE $B=Q^{\top}A\in\mathbb{R}^{l\times n}$, and compute SVD of the small matrix:
		$(\tilde{U},\Sigma,V)=\mathrm{SVD}(B)$, and $U=Q\tilde{U}$.
		\STATE Keep only the first $\hat r$ singular triplets:
		$U\gets U_{:,1:\hat r}$, $\Sigma\gets\Sigma_{1:\hat r,1:\hat r}$, and $V\gets V_{:,1:\hat r}$.
		
	\end{algorithmic}
\end{algorithm}

\subsection{Residual Plastic Subspace Construction}

\textbf{Motivation.}
Previous methods~\cite{infloraCVPR24,vptnspNIPS-24} approximate the
null space $\boldsymbol{V}_{\rm null}$ by
$
\sum_{i=1}^{t-1}
\|\boldsymbol{X}^{i}\boldsymbol{V}_{\rm null}\|_F^2 \approx 0 .
$
Such directions reduce historical interference but do not explicitly
maximize current-task representation. We observe on 10S-ImageNetA
that null-space directions exhibit similar activation patterns for
old and current tasks (Figure.~\ref{fig:sp_curve}), indicating limited
task selectivity.
Therefore, we argue that plasticity should not be obtained by
merely avoiding old knowledge, but by discovering new adaptation
capacity beyond preserved stable representations.

\textbf{Residual Plastic Subspace Construction.}
The plastic subspace captures current-task feature variations
relative to historical feature activity while remaining orthogonal
to the stable subspace. Building on the historical whitening in
LoDA~\cite{he2026task}, we use a symmetric whitening operator and
incorporate the stable-subspace constraint into both spectral
selection and the final initialization.
Let $\boldsymbol{M}^{1:t-1}$ and $\boldsymbol{M}^{t}$ denote the
historical and current-task feature Gram matrices, respectively.
Given the stable down-projection $\boldsymbol{A}_S$ with
orthonormal rows, we define
\begin{align}
	\boldsymbol{F}_H
	=
	\left(
	\boldsymbol{M}^{1:t-1}+\epsilon\boldsymbol{I}
	\right)^{-1/2}, 
	\boldsymbol{P}_S
	=
	\boldsymbol{I}-\boldsymbol{A}_S^\top\boldsymbol{A}_S ,
\end{align}
where $\epsilon>0$ is a damping coefficient and
$\boldsymbol{P}_S$ projects onto the orthogonal complement of
the stable subspace. We then construct the residual Gram matrix
\begin{equation}
	\widetilde{\boldsymbol{M}}_t
	=
	\boldsymbol{P}_S
	\boldsymbol{F}_H
	\boldsymbol{M}^{t}
	\boldsymbol{F}_H
	\boldsymbol{P}_S .
\end{equation}
The whitening operator attenuates directions with high
historical feature energy. The projection restricts spectral
selection to directions outside the stable subspace. We extract
the leading $r_p$ left singular vectors using randomized SVD:
$
	\boldsymbol{U}_P
	=
	\operatorname{RSVD}_{r_p}
	\left(\widetilde{\boldsymbol{M}}_t\right),
$
where $\operatorname{RSVD}_{r_p}$ returns the matrix of leading
left singular vectors. Finally, we map the selected directions
back to the input feature space using $\boldsymbol{F}_H$ and
reapply $\boldsymbol{P}_S$ to remove any stable components
introduced by this mapping. The plastic down-projection is
initialized as
\begin{equation}
	\boldsymbol{A}_P
	=
	\left[
	\operatorname{QR}_{Q}
	\left(
	\boldsymbol{P}_S\boldsymbol{F}_H\boldsymbol{U}_P
	\right)
	\right]^\top ,
\end{equation}
where $\operatorname{QR}_{Q}$ returns the orthonormal factor
of the reduced QR decomposition. When
$\boldsymbol{P}_S\boldsymbol{F}_H\boldsymbol{U}_P$ has full column
rank, the resulting $\boldsymbol{A}_P$ has $r_p$ orthonormal rows
and satisfies $\boldsymbol{A}_P\boldsymbol{A}_S^\top=\boldsymbol{0}$.

\subsection{Adaptive Stable-Plastic Subspace Rank Balancing}
We split the total LoRA rank $2\leq r\leq n$ based on the spectrum of $\boldsymbol{M}^{1:t}=\boldsymbol{M}^{1:t-1}+\boldsymbol{M}^t$. Let $E_k=\sum_{i=1}^{k}\sigma_i(\boldsymbol{M}^{1:t})$, with singular values in descending order. For $\tau_e\in(0,1]$, we set
\[
 k_\tau=\min\{k\in\{1,\ldots,n\}: E_k\geq\tau_e E_n\}.
\]
We allocate $r_s=\min\{k_\tau,r-1\}$ to the stable subspace and $r_p=r-r_s$ to the plastic subspace. This cap reserves at least one plastic direction even when the energy threshold cannot be met within the rank budget.

\subsection{LoRA Subspace Recalibration and Merging}

After training on task $t$, we recalibrate the stable-branch
update before merging it into the backbone. The stable branch
encodes directions that are active on past tasks, so adding its
current-task update in full can change past-task representations.
We therefore jointly recalibrate the columns of the stable
up-projection $\boldsymbol{B}_S$ while keeping the down-projection
$\boldsymbol{A}_S$ fixed.

Let $\boldsymbol{X}^{i}$ denote the layer input features of task
$i$, with one feature vector per row. We define
$\boldsymbol{M}^{t}=(\boldsymbol{X}^{t})^\top\boldsymbol{X}^{t}$
and
$\boldsymbol{M}^{1:t-1}
=\sum_{i<t}(\boldsymbol{X}^{i})^\top\boldsymbol{X}^{i}$.
Their projections onto the stable subspace are
$
	\boldsymbol{C}_{S,\mathrm{new}}^{t}
	= \boldsymbol{A}_S \boldsymbol{M}^{t}
	\boldsymbol{A}_S^\top, 
	\boldsymbol{C}_{S,\mathrm{old}}^{t}
	= \boldsymbol{A}_S \boldsymbol{M}^{1:t-1}
	\boldsymbol{A}_S^\top.
$
We
choose the recalibrated up-projection $\boldsymbol{B}_S^\star$
to preserve the learned stable-branch output on the current task
while limiting the additional output on past tasks:
\begin{equation}
	\label{eq:stable_recalibration_objective}
	\begin{aligned}
		\boldsymbol{B}_S^\star
		= \arg\min_{\widetilde{\boldsymbol{B}}_S}\;
		&\left\|
		\boldsymbol{X}^{t}
		\bigl[
		(\widetilde{\boldsymbol{B}}_S-\boldsymbol{B}_S)
		\boldsymbol{A}_S
		\bigr]^\top
		\right\|_F^2 \\
		&+\sum_{i<t}
		\left\|
		\boldsymbol{X}^{i}
		(\widetilde{\boldsymbol{B}}_S\boldsymbol{A}_S)^\top
		\right\|_F^2.
	\end{aligned}
\end{equation}
The second term uses zero incremental output as the target on
past tasks, whose existing outputs are carried by
$\boldsymbol{W}^{t-1}$. The normal equation for
\eqref{eq:stable_recalibration_objective} is
\begin{equation}
	\boldsymbol{B}_S^\star
	\bigl(\boldsymbol{C}_{S,\mathrm{new}}^{t}
	+\boldsymbol{C}_{S,\mathrm{old}}^{t}\bigr)
	= \boldsymbol{B}_S\boldsymbol{C}_{S,\mathrm{new}}^{t}.
\end{equation}
This yields the closed-form recalibration
\begin{equation}
	\label{eq:closed_form_matrix}
	\begin{aligned}
		\boldsymbol{B}_S^\star
		= \boldsymbol{B}_S\boldsymbol{\Lambda}_S, 
		\boldsymbol{\Lambda}_S
		&= \boldsymbol{C}_{S,\mathrm{new}}^{t}
		\bigl(\boldsymbol{C}_{S,\mathrm{new}}^{t}
		+\boldsymbol{C}_{S,\mathrm{old}}^{t}\bigr)^\dagger,
	\end{aligned}
\end{equation}
where ${}^\dagger$ denotes the Moore--Penrose pseudoinverse.
The recalibration matrix
$\boldsymbol{\Lambda}_S\in\mathbb{R}^{r_s\times r_s}$
accounts for correlations between stable-subspace directions
through the off-diagonal entries of the projected Gram matrices.
The solution uses the accumulated historical Gram matrix directly. LoDA~\cite{he2026task} rescales each rank-one component independently, whereas our method jointly recalibrates the stable up-projection using the off-diagonal entries of the projected Gram matrices.
The plastic branch is designed to capture directions useful for
current-task adaptation. We merge its update directly and combine
the two branches as
\begin{equation}
	\label{eq:subspace_merging}
	\boldsymbol{W}^{t}
	\leftarrow
	\boldsymbol{W}^{t-1}
	+
	\begin{bmatrix}
		\boldsymbol{B}_S\boldsymbol{\Lambda}_S
		& \boldsymbol{B}_P
	\end{bmatrix}
	\begin{bmatrix}
		\boldsymbol{A}_S \\
		\boldsymbol{A}_P
	\end{bmatrix}.
\end{equation}

\section{Experiments}

\begin{table*}[t]
	\centering
	\caption{Results over 10 tasks on ImageNet-R, ImageNet-A, CIFAR-100, and CUB. SP-LoRA results are averaged over three seeds. All baseline  in Table taken from  LoDA~\cite{he2026task}. Best and second-best results are \textbf{bold} and \underline{underlined}.}
	\small
	\setlength{\tabcolsep}{1.5pt}
	\begin{tabular}{@{}lccccccccc@{}}
		\toprule[1pt]
		
		\multirow{2}*{Method} &
		\multirow{2}*{Venue}
		&\multicolumn{2}{c}{10S-ImageNetR}
		&\multicolumn{2}{c}{10S-ImageNetA}
		&\multicolumn{2}{c}{10S-CIFAR100}
		&\multicolumn{2}{c}{10S-CUB}\\
		&
		&
		$\mathcal{A}_{Last}\uparrow$
		&$\mathcal{A}_{Avg}\uparrow$
		&$\mathcal{A}_{Last}\uparrow$
		&$\mathcal{A}_{Avg}\uparrow$
		&$\mathcal{A}_{Last}\uparrow$
		&$\mathcal{A}_{Avg}\uparrow$
		&$\mathcal{A}_{Last}\uparrow$
		&$\mathcal{A}_{Avg}\uparrow$\\
		\hline
		
		L2P
		& CVPR'22
		& $72.34_{\pm0.17}$
		& $77.36_{\pm0.64}$
		& $44.04_{\pm0.93}$
		& $51.24_{\pm2.26}$
		& $84.06_{\pm0.88}$
		& $88.26_{\pm1.34}$
		& $67.02_{\pm1.90}$
		& $79.62_{\pm1.60}$\\
		
		DualPrompt
		& ECCV'22
		& $69.10_{\pm0.62}$
		& $74.28_{\pm0.66}$
		& $53.19_{\pm0.74}$
		& $64.59_{\pm0.08}$
		& $86.93_{\pm0.24}$
		& $91.13_{\pm0.32}$
		& $68.48_{\pm0.47}$
		& $80.59_{\pm1.50}$\\
		
		CODAPrompt
		& CVPR'23
		& $73.31_{\pm0.50}$
		& $78.47_{\pm0.53}$
		& $52.08_{\pm0.12}$
		& $63.92_{\pm0.12}$
		& $83.21_{\pm3.39}$
		& $87.71_{\pm3.17}$
		& $77.23_{\pm1.12}$
		& $81.90_{\pm0.85}$\\
		
		InfLoRA
		& CVPR'24
		& $74.75_{\pm0.64}$
		& $80.67_{\pm0.55}$
		& $49.20_{\pm1.12}$
		& $60.92_{\pm0.61}$
		& $86.75_{\pm0.35}$
		& $91.72_{\pm0.15}$
		& $70.82_{\pm0.23}$
		& $81.39_{\pm0.14}$\\
		
		SD-LoRA
		& ICLR'25
		& $77.34_{\pm0.35}$
		& $82.04_{\pm0.24}$
		& $55.96_{\pm0.73}$
		& $64.95_{\pm1.63}$
		& $88.01_{\pm0.31}$
		& $92.54_{\pm0.18}$
		& $77.48_{\pm0.20}$
		& $85.59_{\pm0.44}$\\
		
		Bi-LoRA
		& CVPR'25
		& ${77.95}_{\pm0.14}$
		& ${81.52}_{\pm0.26}$
		& --
		& --
		& ${87.46}_{\pm0.76}$
		& ${92.50}_{\pm0.62}$
		& --
		& --\\
		
		PLAN
		& ICCV'25
		& ${75.25}_{\pm0.42}$
		& ${80.41}_{\pm0.56}$
		& --
		& --
		& ${87.54}_{\pm0.31}$
		& ${92.21}_{\pm0.35}$
		& --
		& --\\
		
		LoRA-P\&M
		& NIPS'25
		& $79.95_{\pm0.18}$
		& $85.29_{\pm0.93}$
		& ${56.57}_{\pm0.78}$
		& ${65.35}_{\pm1.81}$
		& $88.45_{\pm0.35}$
		& $92.89_{\pm1.13}$
		& ${78.29}_{\pm0.50}$
		& ${83.39}_{\pm0.61}$\\
		
		CoSO
		& NIPS'25
		& $81.10_{\pm0.39}$
		& ${85.56}_{\pm0.13}$
		& --
		& --
		& ${88.77}_{\pm0.16}$
		& ${92.99}_{\pm0.23}$
		& --
		& --\\
		
		LoDA
		& ICML'26
		& $\underline{81.93}_{\pm0.20}$
		& $\underline{86.90}_{\pm0.40}$
		& $\underline{62.59}_{\pm0.64}$
		& $\underline{70.87}_{\pm1.61}$
		& $\underline{90.47}_{\pm0.06}$
		& ${93.46}_{\pm1.42}$
		& $\underline{81.74}_{\pm0.78}$
		& $\underline{89.35}_{\pm0.98}$\\
		
		SplitLoRA
		& ICLR'26
		& ${81.00}_{\pm0.17}$
		& ${85.84}_{\pm0.62}$
		& --
		& --
		& ${90.33}_{\pm0.73}$
		& $\underline{93.70}_{\pm0.32}$
		& --
		& --\\
		
		\midrule
		\texttt{SP-LoRA (Ours)}
		& --
		& $\mathbf{82.02_{\pm0.25}}$
		& $\mathbf{86.91_{\pm0.28}}$
		& $\mathbf{62.61_{\pm0.52}}$
		& $\mathbf{71.27_{\pm1.02}}$
		& $\mathbf{90.53_{\pm0.12}}$
		& $\mathbf{93.81_{\pm1.15}}$
		& $\mathbf{81.87_{\pm0.55}}$
		& $\mathbf{89.47_{\pm0.42}}$\\
		
		\bottomrule[1pt]
		
	\end{tabular}
	\label{tab:sota-tab1}
\end{table*}

\begin{table*}[!t]
	\centering
	\caption{Results on ImageNet-R (5 and 20 sessions), ImageNet-A (20 sessions), and DomainNet (10 sessions). All baseline  in Table taken from  LoDA~\cite{he2026task}.}
	\small
	\setlength{\tabcolsep}{1.8pt}
		\begin{tabular}{@{}lccccccccc@{}}
			\toprule[1pt]
			
			\multirow{2}*{Method}
			& \multirow{2}*{Venue}
			& \multicolumn{2}{c}{5S-ImageNetR}
			& \multicolumn{2}{c}{20S-ImageNetR}
			& \multicolumn{2}{c}{20S-ImageNetA}
			& \multicolumn{2}{c}{10S-DomainNet} \\
			&
			&
			$\mathcal{A}_{Last}\uparrow$
			&$\mathcal{A}_{Avg}\uparrow$
			&$\mathcal{A}_{Last}\uparrow$
			&$\mathcal{A}_{Avg}\uparrow$
			&$\mathcal{A}_{Last}\uparrow$
			&$\mathcal{A}_{Avg}\uparrow$
			&$\mathcal{A}_{Last}\uparrow$
			&$\mathcal{A}_{Avg}\uparrow$\\
			\hline
			
			L2P & CVPR'22
			& $70.83_{\pm0.58}$ & $78.34_{\pm0.47}$
			& $69.64_{\pm0.42}$ & $75.28_{\pm0.57}$
			& $40.48_{\pm1.78}$ & $49.62_{\pm1.46}$
			& $81.17_{\pm0.83}$ & $87.43_{\pm0.95}$ \\
			
			DualPrompt & ECCV'22
			& $73.05_{\pm0.50}$ & $79.47_{\pm0.40}$
			& $66.61_{\pm0.58}$ & $72.45_{\pm0.37}$
			& $42.28_{\pm1.94}$ & $53.39_{\pm1.64}$
			& $81.70_{\pm0.78}$ & $87.80_{\pm0.99}$ \\
			
			CODAPrompt & CVPR'23
			& $74.91_{\pm0.33}$ & $79.25_{\pm0.53}$
			& $69.96_{\pm0.50}$ & $75.34_{\pm0.85}$
			& $44.62_{\pm1.92}$ & $54.86_{\pm0.50}$
			& $80.04_{\pm0.79}$ & $86.27_{\pm0.82}$ \\
			
			InfLoRA & CVPR'24
			& $77.52_{\pm0.37}$ & $82.01_{\pm0.12}$
			& $71.01_{\pm0.45}$ & $77.28_{\pm0.45}$
			& $46.81_{\pm2.30}$ & $57.13_{\pm0.95}$
			& $81.45_{\pm0.68}$ & $87.55_{\pm0.57}$ \\
			
			SD-LoRA & ICLR'25
			& $79.15_{\pm0.20}$ & $83.01_{\pm0.42}$
			& $75.26_{\pm0.37}$ & $80.22_{\pm0.72}$
			& $49.12_{\pm1.78}$ & $59.63_{\pm1.57}$
			& $81.01_{\pm0.42}$ & $86.85_{\pm0.40}$ \\
			
			Bi-LoRA & CVPR'25
			& $78.32_{\pm0.37}$ & $83.31_{\pm0.52}$
			& $72.41_{\pm0.65}$ & $79.28_{\pm0.76}$
			& -- & --
			& $76.56_{\pm0.41}$ & $83.20_{\pm0.35}$ \\
			
			LoRA-P\&M & NIPS'25
			& $81.47_{\pm0.56}$ & $85.96_{\pm0.52}$
			& $76.37_{\pm0.09}$ & $82.77_{\pm0.31}$
			& ${52.27}_{\pm1.84}$ & ${62.15}_{\pm1.33}$
			& ${84.35}_{\pm0.48}$ & ${89.43}_{\pm0.27}$ \\
			
			CoSO & NIPS'25
			& ${82.10}_{\pm0.13}$ & ${86.38}_{\pm0.07}$
			& ${78.19}_{\pm0.28}$ & ${83.69}_{\pm0.12}$
			& -- & --
			& -- & -- \\
			
			LoDA & ICML'26
			& $\underline{83.37}_{\pm0.14}$ & $\underline{87.46}_{\pm0.41}$
			& $\underline{78.96}_{\pm0.23}$ & $\underline{84.94}_{\pm0.17}$
			& $\underline{55.74}_{\pm1.89}$ & $\underline{65.54}_{\pm2.43}$
			& $\underline{85.49}_{\pm0.11}$ & $\underline{90.15}_{\pm0.42}$ \\
			
			SplitLoRA & ICLR'26
			& ${81.92}_{\pm0.29}$ & ${85.85}_{\pm0.55}$
			& ${78.82}_{\pm0.28}$ & ${84.57}_{\pm0.44}$
			& -- & --
			& ${84.31}_{\pm0.23}$ & ${88.99}_{\pm0.57}$ \\
			
			\midrule
			\texttt{SP-LoRA (Ours)} & --
			& $\mathbf{83.41}_{\pm0.18}$ & $\mathbf{87.56}_{\pm0.32}$
			& $\mathbf{79.13}_{\pm0.18}$ & $\mathbf{85.02}_{\pm0.21}$
			& $\mathbf{55.86}_{\pm0.61}$ & $\mathbf{65.61}_{\pm0.64}$
			& $\mathbf{85.61}_{\pm0.10}$ & $\mathbf{90.21}_{\pm0.32}$ \\
			
		\bottomrule[1pt]
		
	\end{tabular}
	\label{tab:sota-tab2}
\end{table*}

\begin{table*}[!t]
\centering
\caption{Ablation Studies on ImageNetR and ImageNetA under 10 and 20 incremental sessions.  The Idx-1 is taken from LoDA}\label{tab: ablation-study}
\small
\setlength{\tabcolsep}{2.8pt}
\begin{tabular}{@{}cccccccccccc@{}}
\toprule[1pt]
\multirow{2}*{Idx} & 
\multirow{2}*{$\mathbf{A}_S$} &
\multirow{2}*{$\mathbf{A}_P$} & 
\multirow{2}*{Adaptive $r$} &
\multicolumn{2}{c}{10S-ImageNetR} & 
\multicolumn{2}{c}{10S-ImageNetA} &
\multicolumn{2}{c}{20S-ImageNetR} &
\multicolumn{2}{c}{20S-ImageNetA}\\
& {} & {} & {} 
&$\mathcal{A}_{Last} \uparrow $
&$\mathcal{A}_{Avg} \uparrow $
&$\mathcal{A}_{Last} \uparrow $
&$\mathcal{A}_{Avg} \uparrow $ 
&$\mathcal{A}_{Last} \uparrow $
&$\mathcal{A}_{Avg} \uparrow $ 
&$\mathcal{A}_{Last} \uparrow $
&$\mathcal{A}_{Avg} \uparrow $\\
\hline
1& -- & -- & -- & $72.09_{\pm 1.02}$ & $81.02_{\pm 1.00}$ & $53.24_{\pm 1.10}$ & $65.14_{\pm 1.41}$ & $68.25_{\pm 1.18}$ & $78.34_{\pm 0.50}$ & $45.21_{\pm 5.51}$ & $60.79_{\pm 0.16}$\\
2& \textbf{\ding{51}} & -- & -- & $79.23_{\pm 0.24}$ & $85.34_{\pm 0.63}$ & $59.77_{\pm 0.97}$ & $68.91_{\pm 1.25}$ & $76.96_{\pm 0.79}$ & $84.06_{\pm 0.60}$ & $51.92_{\pm 0.38}$ & $62.42_{\pm 1.51}$\\
3& -- & \textbf{\ding{51}} & -- & $79.24_{\pm 0.21}$ & $85.31_{\pm 0.63}$ & $59.86_{\pm 0.56}$ & $69.06_{\pm 1.53}$ & $76.10_{\pm 0.58}$ & $83.25_{\pm 1.32}$ & $51.32_{\pm 0.61}$ & $62.53_{\pm 0.52}$\\
4& \textbf{\ding{51}} & \textbf{\ding{51}} & -- & $81.43_{\pm 0.31}$ & $86.43_{\pm 0.78}$ & $61.63_{\pm 1.20}$ & $69.56_{\pm 1.59}$ & $78.68_{\pm 0.34}$ & $84.55_{\pm 0.48}$ & $53.97_{\pm 0.59}$ & $63.89_{\pm 1.62}$\\
5& \textbf{\ding{51}} & \textbf{\ding{51}} & \textbf{\ding{51}} & {$\mathbf{82.02_{\pm 0.25}}$} & {$\mathbf{86.91_{\pm 0.28}}$} & {$\mathbf{62.61_{\pm 0.52}}$} & {$\mathbf{71.27_{\pm 1.02}}$} & {$\mathbf{79.13_{\pm 0.18}}$} & {$\mathbf{85.02_{\pm 0.21}}$} & {$\mathbf{55.86_{\pm 0.61}}$} & {$\mathbf{65.61_{\pm 0.64}}$}\\
\bottomrule[1pt]

\end{tabular}
\end{table*}

\textbf{Datasets and Evaluation Metrics.} We evaluate our method on five datasets, namely ImageNetR~\cite{imagenet-r}, ImageNetA~\cite{imagenet-a}, CIFAR-100~\cite{cifar100}, CUB~\cite{CUB} and DomainNet~\cite{domainet}. ImageNet-R contains 30,000 images from 200 categories and diverse styles. ImageNet-A includes 7,500 real-world adversarial examples, spanning 200 classes. CIFAR-100 is a standard CL benchmark, including 60,000 32×32 images from 100 classes. DomainNet consists of images from 345 classes across 6 visual domains. Following prior works~\cite{cpromptCVPR24}, we select the top 200 most populous classes for evaluation. 
Following existing PEFT-based methods~\cite{ssaitCVPR24, macilICML2025,11790289}, we report results using 2 metrics: (1) Last accuracy ($\mathcal{A}_{{last}}$), defined as the accuracy over all classes after the final session and (2) Average accuracy ($\mathcal{A}_{Av g}$), defined as the mean accuracy across all incremental sessions.

\textbf{Implementation Details.} All experiments are conducted on a single NVIDIA RTX 4090 GPU. We use ViT-B/16~\cite{ViT} pre-trained on ImageNet-21K~\cite{imagenet-21k} as the backbone. The model is optimized with an SGD optimizer with a Cosine Annealing scheduler. We train each task for 20 epochs with a batch size of 48. The initial learning rate is set to 0.02 for ImageNetR, 0.005 for CUB, and 0.01 for others. Following~\cite{macilICML2025}, we insert \texttt{SP-LoRA} into all attention blocks with rank 64, and employ a cosine classifier for training the classification task. We use visual prototype fusion at inference time.

\subsection{Comparison with Baseline Methods}
We compare \texttt{SP-LoRA} with representative PEFT-based continual learning methods, including prompt-based approaches~\cite{l2pCVPR22, dualpromptECCV22, vqprompt-nips24}, adapter-based approaches~\cite{ssaitCVPR24, laeICCV23}, and recent LoRA-based methods~\cite{infloraCVPR24, sdloraICLR25, planICCV25, cosoNIPS25, lorapmNIPS25}. Results on five benchmarks with diverse incremental settings are reported in Table~\ref{tab:sota-tab1} and Table~\ref{tab:sota-tab2}.
Overall, \texttt{SP-LoRA} consistently achieves state-of-the-art performance across most benchmarks, demonstrating that explicitly decomposing adaptation directions into stable and plastic subspaces provides a better stability--plasticity trade-off. Without feature replay or additional memory buffers, \texttt{SP-LoRA} achieves the best or competitive results on both $A_{Last}$ and $A_{Avg}$.
On challenging ImageNet-scale benchmarks, \texttt{SP-LoRA} obtains clear advantages by effectively preserving transferable knowledge while enabling sufficient adaptation. It achieves $82.02\%$ and $62.61\%$ $A_{Last}$ on 10S-ImageNetR and 10S-ImageNetA, respectively, outperforming previous methods. Similar improvements are observed in long-horizon settings, including 5S- and 20S-ImageNetR, indicating that the proposed stable--plastic decomposition effectively mitigates cumulative representation drift.
The benefits are further highlighted on highly shifted datasets. On 20S-ImageNetA, \texttt{SP-LoRA} achieves the best performance with $55.86\%$ $A_{Last}$ and $65.61\%$ $A_{Avg}$, showing that the learned plastic subspace provides sufficient flexibility for large distribution shifts while maintaining previous knowledge.
On relatively easier benchmarks, including CIFAR100, CUB, and DomainNet, \texttt{SP-LoRA} also consistently achieves leading performance, validating the generality of the proposed approach.

\subsection{Ablation Studies}

We conduct ablation studies on components of the \texttt{SP-LoRA} framework, including the two subspace LoRA ($i.e.$, $\boldsymbol{A}_S$ \& $\boldsymbol{A}_P$) and the \textbf{Adaptive $r$}. The results are shown in Table \ref{tab: ablation-study}. We also built a naive baseline (Idx-1 in Table~\ref{tab: ablation-study}), which sequentially LoRA  using the standard single LoRA module. 

\textbf{Effectiveness of the Two Subspace LoRA.}
As shown in Table~\ref{tab: ablation-study}, both $\mathbf{A}_S$ and $\mathbf{A}_P$ independently improve continual adaptation.
Specifically, $\mathbf{A}_S$ (Idx-2, w/o $\mathbf{A}_P$) improves $\mathcal{A}_{Last}$ by 6.53\%--8.71\% over the baseline (Idx-1), demonstrating that preserving task-shared representations effectively maintains transferable knowledge.
Meanwhile, $\mathbf{A}_P$ (Idx-3, w/o $\mathbf{A}_S$) achieves 6.11\%--7.85\% gains by capturing task-specific variations beyond the stable subspace, enabling plastic adaptation with reduced interference.
Combining $\mathbf{A}_S$ and $\mathbf{A}_P$ (Idx-4) further improves $\mathcal{A}_{Last}$ by 1.72--2.19 percentage points over the best single-branch variant, validating their complementary roles.
$\mathbf{A}_S$ provides a stable update trajectory for retaining previous knowledge, while $\mathbf{A}_P$ introduces novel directions for adapting to emerging tasks.
Together, they achieve a better stability--plasticity trade-off by jointly leveraging shared and task-specific knowledge.

\begin{figure}[tb]
	\centering
	\includegraphics[width=\linewidth]{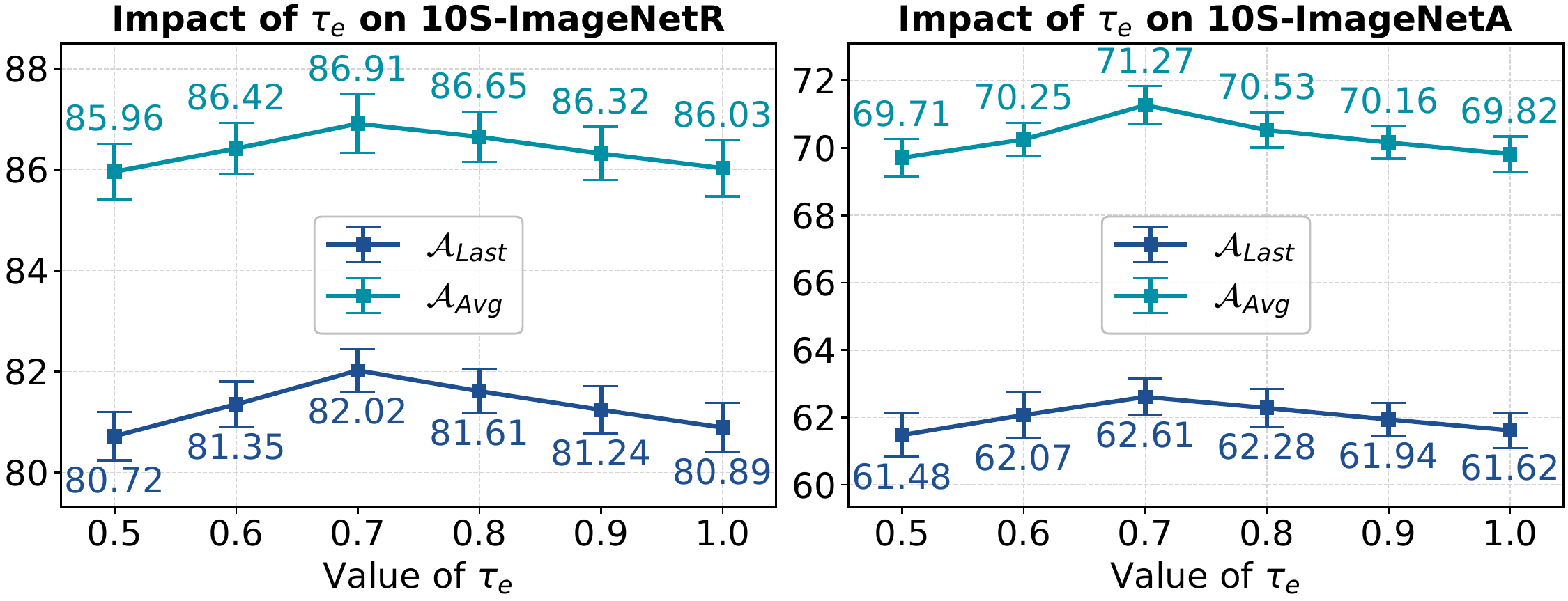}
	\caption{   Ablation study on the energy preservation threshold $\tau_e$ for stable subspace construction. 
	}\label{fig:tau_e_ablation}
\end{figure}
\textbf{Effectiveness of Adaptive Rank Allocation.}
As shown in Table~\ref{tab: ablation-study}, adaptive rank allocation (Idx-5) improves $\mathcal{A}_{Last}$ over the fixed-rank dual-branch design (Idx-4) by 0.59, 0.98, 0.45, and 1.89 percentage points on 10S-ImageNetR, 10S-ImageNetA, 20S-ImageNetR, and 20S-ImageNetA, respectively, corresponding to gains of 0.45--1.89 percentage points. 

\textbf{The Effectiveness of $\tau_e$.}
Figure~\ref{fig:tau_e_ablation} shows that \texttt{SP-LoRA} achieves the best performance with $\tau_e=0.7$. Smaller $\tau_e$ insufficiently preserves previous knowledge, whereas larger $\tau_e$ sacrifices plasticity. This highlights the importance of balancing stable and plastic subspaces.
\begin{table}[!tb]
	\centering
	\caption{Comparison of task isolation methods. }
	\label{tab: ablation-isolated}
	\small
	\setlength{\tabcolsep}{1.5pt}
		\begin{tabular}{@{}l>{\raggedright\arraybackslash}p{0.39\columnwidth}cc@{}}
			\toprule[1pt]
			Dataset & Method & $\mathcal{A}_{Last}\uparrow$ & $\mathcal{A}_{Avg}\uparrow$ \\
			\midrule
			\multirow{4}{*}{\begin{tabular}[c]{@{}c@{}}10S-\\ ImageNetR\end{tabular}}
			& Random Orthogonal & $68.23_{\pm 0.18}$ & $79.05_{\pm 0.62}$ \\
			& Adam-NSCL    & $74.50_{\pm 0.77}$ & $82.29_{\pm 1.12}$ \\
			& InfLoRA      & $75.15_{\pm 0.37}$ & $82.57_{\pm 0.84}$ \\
			& \texttt{SP-LoRA (Ours)} $\mathbf{A}_P$ & $\mathbf{79.24_{\pm 0.21}}$ & $\mathbf{85.31_{\pm 0.63}}$ \\
			\midrule
			\multirow{4}{*}{\begin{tabular}[c]{@{}c@{}}10S-\\ ImageNetA\end{tabular}}
			& Random Orthogonal & $53.48_{\pm 1.47}$ & $64.34_{\pm 1.86}$ \\
			& Adam-NSCL & $55.95_{\pm 1.84}$ & $66.94_{\pm 2.03}$ \\
			& InfLoRA      & $57.10_{\pm 0.96}$ & $67.55_{\pm 1.94}$ \\
			& \texttt{SP-LoRA (Ours)} $\mathbf{A}_P$ & $\mathbf{59.86_{\pm 0.56}}$ & $\mathbf{69.06_{\pm 1.53}}$ \\
			\bottomrule[1pt]
	\end{tabular}
\end{table}

\subsection{More Analysis}

\textbf{Comparison with other task isolation methods.}
To validate our plastic subspace construction, we compare $\mathbf{A}_P$ (w/o $\mathbf{A}_S$, rank=32) with representative task isolation methods in Table \ref{tab: ablation-isolated}. 
Adam-NSCL~\cite{2021nullspace} and InfLoRA~\cite{infloraCVPR24} reduce interference by avoiding directions activated by previous tasks, but may overlook their relevance to the current task, limiting plasticity. 
Our plastic subspace extracts residual task-specific variations beyond the stable knowledge subspace, yielding a more task-discriminative adaptation space.

\begin{table}[!tb]
	\centering
	\caption{Computational and storage overhead 20S-ImageNetR.}
	\label{tab:storage-overhead}
	\small
	\setlength{\tabcolsep}{1.5pt}
		\begin{tabular}{@{}lccc|ccc@{}}
			\toprule[1pt]
			\multirow{2}{*}{Method} &
			\multicolumn{3}{c|}{Training} &
			\multicolumn{3}{c}{Inference} \\
			\cmidrule(lr){2-7}
			& \makecell{Extra\\Mem.} 
			& \makecell{Train\\GFLOPs}
			& \makecell{Init.\\s/task}
			& \makecell{Extra\\Params} 
			& \makecell{Infer.\\GFLOPs} 
			& $\mathcal{A}_{Last}$ \\
			\midrule
			InfLoRA 
			& 11.3MB & 17.67 & 52.6 & 0.00M & 17.60 & 71.01\\
			
			SD-LoRA
			& 14.1MB & 20.51 & 15.6 & 0.00M & 17.60 & 75.26 \\
			
			VPT-NSP   
			& 28.4MB & 17.72 & 56.4 & 0.09M & 17.72 & 76.13 \\
			
			VPT-CPG 
			& 28.4MB & 17.72 & 52.1 & 1.66M & 17.72 & 75.33 \\
			
			LoDA  
			& 27.0MB & 18.06 & 128.4 & 0.00M & 17.60 & 78.96 \\
			
			\texttt{SP-LoRA} 
			& 27.0MB & 17.71 & 10.6 & 0.00M & 17.60 & \textbf{79.13}\\
			
			\bottomrule[1pt]
	\end{tabular}
\end{table}

\textbf{Overhead Analysis.}
We evaluate the computational and memory overhead of \texttt{SP-LoRA} on 20S-ImageNetR in Table~\ref{tab:storage-overhead}.
This efficiency is enabled by RSVD, which efficiently approximates dominant feature subspaces without expensive full decomposition. 
\texttt{SP-LoRA} maintains cumulative feature statistics $\boldsymbol{M}^{1:t-1}\in\mathbb{R}^{L\times n\times n}$, requiring only 27.0MB memory for ViT-B/16, independent of the number of tasks. Moreover, it introduces marginal training overhead (17.71 GFLOPs) and no additional inference cost, achieving a strong accuracy-efficiency trade-off for long-horizon CL.

\section{Conclusion}

In this work, we revisit LoRA-based CL from the perspective of stability–plasticity subspace decomposition. We reveal that the effectiveness of LoRA adaptation is fundamentally determined by the projection of task features onto its down-projection subspace, providing a principled way to control knowledge sharing and task-specific adaptation. Based on this insight, we propose \texttt{SP-LoRA}, which decomposes the LoRA update space into a stable subspace and a plastic subspace. The stable subspace preserves transferable knowledge shared across tasks, while the plastic subspace captures truly task-specific adaptation directions with minimal interference.  After training, we consolidate the learned updates into the backbone through a feature-level recalibration merging strategy. Overall, \texttt{SP-LoRA} provides a new perspective for CL, demonstrating subspace decomposition offers an effective paradigm for balancing stability and plasticity in LoRA.

\section*{Acknowledgments}

This work was supported by the National Natural Science Foundation of China (No. 62276182), Ant Group through CAAI-Ant Group Research Fund, and GBA Ascend Application Innovation Institute, Guangdong Laboratory of Artificial Intelligence and Digital Economy (SZ), under Grant No. GML-ST-2026-30.

\bibliography{aaai2027}



\end{document}